\documentclass[journal,10pt,letterpaper]{IEEEtran}
\usepackage[T1]{fontenc}
\usepackage[utf8]{inputenc}
\usepackage{newtxtext,newtxmath}
\usepackage{cite,graphicx,booktabs,array,multirow,tabularx}
\usepackage{amsmath,bm}
\usepackage{microtype,placeins}
\usepackage{xcolor,url}
\usepackage[hidelinks]{hyperref}
\hypersetup{pdftitle={Useful Complementarity in Vehicle Re-Identification: Accuracy and Computational Cost},pdfauthor={Yu Wang and Hongyu Yang},pdfsubject={Vehicle image retrieval: representation complementarity and computational cost},pdfkeywords={Computer vision, Image processing, Road transportation, vehicle re-identification, multi-branch representation learning}}
\graphicspath{{figures/}}
\newcommand{\meanstd}[2]{\ensuremath{#1\!\pm\!#2}}
\begin{document}
\bstctlcite{bstcontrol}
\title{Useful Complementarity in Vehicle Re-Identification:\\Accuracy and Computational Cost}
\author{Yu Wang and Hongyu Yang\\
\small E-mail: \href{mailto:wangyu@cn-es.com}{wangyu@cn-es.com}; \href{mailto:yanghongyu@cn-es.com}{yanghongyu@cn-es.com}%
\thanks{Yu Wang and Hongyu Yang are with Huahuan (Yunnan) Technology Co., Ltd., Yunnan, China.}}
\markboth{Preprint}{Wang and Yang: Useful Complementarity in Vehicle Re-Identification}
\maketitle

\begin{abstract}
Vehicle re-identification must distinguish visually similar vehicles despite changes in viewpoint and illumination. Combining several feature branches can recover discriminative details, but it also increases the computation and storage needed to search traffic-camera image collections. With strong pretrained encoders, it is unclear when this additional complexity provides useful identity information. We address this question by separating the effects of joint training, feature aggregation, and the interface used to export descriptors. We compare independent and jointly trained representations under fixed-weight retrieval, examine the geometry and activity of their features, and measure encoder and gallery-search costs. These comparisons lead to a deployment-oriented evaluation protocol that judges each representation against an explicit retrieval reference and an application-defined resource budget. The final dual-encoder model improves mean average precision over its strongest component by 2.16 and 1.79 percentage points on VeRi-776 and VeRi-Wild, respectively. Other combinations lose accuracy, while changing the normalization interface can reverse the outcome without retraining. Compression further reduces gallery costs, although similar early-rank accuracy can conceal substantial deterioration in the returned candidate list. The results identify where additional representations are useful and how to assess their cost before deployment.
\end{abstract}


\section{Introduction}
\IEEEPARstart{V}{ehicle} re-identification must distinguish nearly identical cars while matching views that may share little visible detail~\cite{veri,veriwild,pven}. It retrieves images of the same vehicle from traffic-camera collections, supplying appearance evidence for applications such as multi-camera tracking and travel-time measurement~\cite{cityflow,huangTravelTime}. This paper examines the image-retrieval component.

Combining local and global features, or convolutional and attention-based paths, can recover complementary detail~\cite{pven,transreid,mbr}. Each addition also increases what must be computed and stored. A small ranking improvement may therefore require substantial extraction or search cost, a concern recognized in scalable vehicle re-identification~\cite{scalableSelfSupervision}. Strong pretrained encoders~\cite{dinov2,dinov3} make this tradeoff harder to predict: an added branch may supply new identity evidence, duplicate existing features, or introduce competing similarity scores.

The comparison must distinguish learning from inference. Joint training may improve a branch before concatenation, while aggregation and batch normalization can separately change its ranking~\cite{bnneck}. A better training recipe thus need not justify retaining every output; conversely, individually weaker features may still form a useful combination. We examine these effects alongside encoder and gallery costs, using feature geometry and residual activity to interpret the outcomes. The evidence extends the limited-gain observations of our earlier study~\cite{priorstudy} to a wider set of configurations.

The paper makes two contributions:
\begin{enumerate}
\item A controlled empirical analysis separating training-configuration effects from fixed-weight aggregation, with normalization and functional measurements explaining when additional descriptors help retrieval.
\item A deployment-oriented evaluation protocol specifying identity-disjoint development data, a fixed feature interface and retrieval output, and application-defined quality and resource requirements. Encoder and candidate-list experiments illustrate the resulting tradeoffs.
\end{enumerate}
The protocol supports reproducible comparisons; its tolerances remain application-specific, and it is not an automatically optimized selector.

\section{Related Work}
\label{sec:related}

\subsection{Vehicle Association for Transportation Measurement}
CityFlow~\cite{cityflow} formalizes vehicle association across separated cameras. Application studies use matched observations for lane-level travel times~\cite{laneTravelTime} and combine appearance, observation sequences, and signal information to estimate corridor travel-time distributions~\cite{huangTravelTime}. Visual retrieval supplies candidate correspondences to these systems; its ranking quality and resource requirements are the components evaluated here. These applications motivate efficient appearance matching, but evaluating retrieval alone does not establish improvements in traffic operations or complete trajectory reconstruction.

\subsection{Discriminative Features under Resource Constraints}
The parsing-based view-aware embedding network~\cite{pven} aligns commonly visible regions, transformer-based object re-identification~\cite{transreid} combines global and patch-level representations, and Strength in Diversity~\cite{mbr} encourages specialization through convolutional and attention paths. These approaches seek identity evidence that one representation may overlook.

Richer features also require computation and supervision. Self-supervised and boosted vehicle re-identification~\cite{scalableSelfSupervision} improves representations through auxiliary learning without retaining corresponding inference modules, evaluating both resource costs and multi-camera tracking. DINOv2 and DINOv3~\cite{dinov2,dinov3}, Contrastive Language--Image Pretraining~\cite{clip}, and identity-oriented adaptation~\cite{clipreid} further strengthen the starting representation. Additional branches must therefore be assessed for their realized contribution, not only intended diversity.

\subsection{Assessing Additional Representations}
Centered kernel alignment~\cite{cka} measures geometric similarity, while ensemble theory~\cite{ensemble_diversity} relates diversity to performance under specified losses. Retrieval also depends on relevant-image positions; heterogeneous relational complement learning~\cite{heterogeneousComplement} addresses feature integration and camera-sensitive evaluation. Batch-normalization necks~\cite{bnneck} further show why the export interface matters. Building on earlier limited-gain observations~\cite{priorstudy}, we combine independent references, fixed-weight comparisons, and resource measurements to assess which outputs merit retention.

\section{Retrieval Task and Evaluation Protocol}
\label{sec:framework}

\subsection{Vehicle-Image Retrieval}
\begin{figure*}[!t]
\centering
\includegraphics[width=\textwidth]{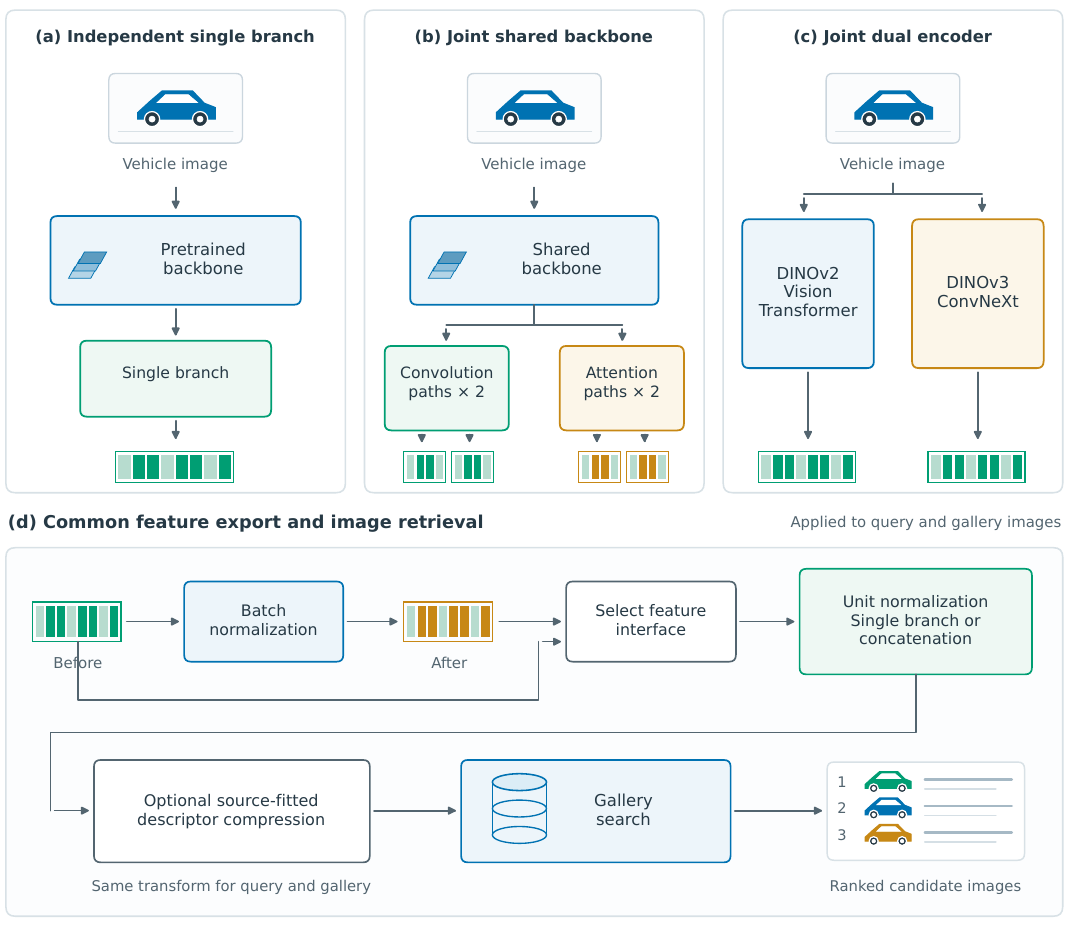}
\caption{Evaluated networks and their common image-retrieval interface. (a) Independently trained single branch. (b) A shared backbone with two convolutional and two attention paths; grouped outputs and shared-input projections are additional configurations described in the text. (c) Separate DINOv2 and DINOv3 encoders. (d) Each descriptor is exported before or after batch normalization, unit-normalized, and used alone or concatenated before optional source-fitted compression and gallery search. Vehicle and ranking symbols are schematic.}
\label{fig:model_architecture}
\end{figure*}

A query vehicle crop is used to rank gallery images by visual similarity. Figure~\ref{fig:model_architecture} shows the evaluated networks and export interfaces. The retrieval configuration comprises the executable encoder, exported descriptor, and search rule: additional branches affect extraction, while descriptor dimension and compression affect gallery storage and matching.

\subsection{Distinguishing Better Learning from Better Aggregation}
We compare an independently trained single branch, a specified joint-model branch, and joint-model concatenation. For metric $M$ on identical ordered image lists, filtering, and precision, and branch $h$ specified before evaluation,
\begin{align}
\Delta_{\mathrm{configuration}}
&=M(\text{joint branch }h)-M(\text{independent branch}),\\
\Delta_{\mathrm{aggregation}}
&=M(\text{joint concatenation})-M(\text{joint branch }h).
\label{eq:decomposition}
\end{align}
Their sum is the complete-system gain. The configuration term includes capacity, objectives, schedule, and optimization budget; the aggregation term changes only the exported descriptors at fixed weights.

The original development reference is a transformer metric branch; functional and cost comparisons use a fixed convolutional classification branch. These names denote roles: every controlled four-branch output receives classification and triplet supervision. The strongest native individual branch supplies an additional retrospective reference, not a deployment selection.

\subsection{Deployment-Oriented Evaluation Criteria}
\label{subsec:acceptance_protocol}
Choose a deployable single-output reference on identity-disjoint development data and reserve final testing from further selection. Fix feature export, normalization, filtering, and candidate-list length. Use mean average precision and Rank-1 for full-gallery retrieval, and actual list quality and recall for truncated retrieval.

Declare the minimum quality, tolerated loss, and limits on extraction latency, descriptor storage, and search latency. Retain additional features when their reproducible benefit meets these limits; accept a cheaper representation when its loss remains tolerable. The experiments illustrate these comparisons retrospectively; prospective use must lock the selection before final evaluation.

\section{Experimental Design}
\label{sec:protocol}

\subsection{Models, Data, and Evaluation Settings}
\begin{figure*}[!tp]
\centering
\includegraphics[width=\textwidth]{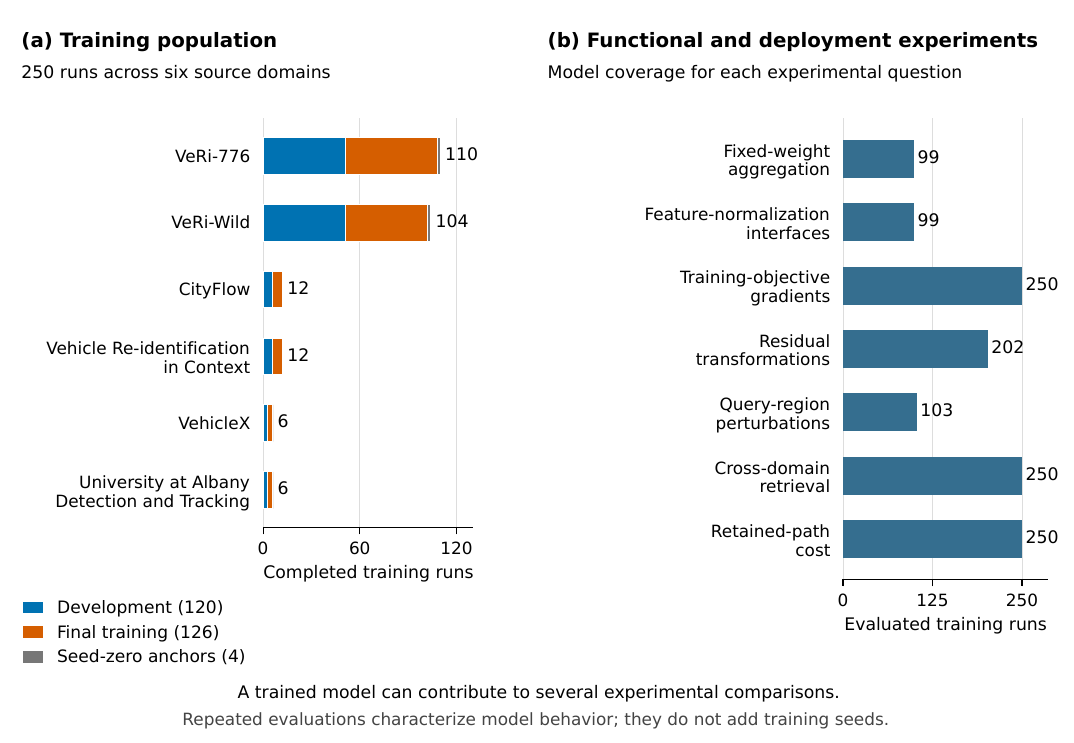}
\caption{Archive coverage across training settings and experimental questions. Left: 250 training runs across six source datasets, including development, final training, and four additional seed-zero reference runs. Mixed-data and adaptation experiments are grouped by their target training domain. Right: model coverage for the comparisons of feature aggregation, functional activity, transfer, and deployment cost. Counts include training-image fit controls; the primary retrieval summaries use the eligible subsets specified in Table~\ref{tab:experiment_design}. The same model can enter several comparisons, so counts are not additive.}
\label{fig:corpus_coverage}
\end{figure*}

The study comprises 250 runs across 42 configurations: 120 development, 126 final-training, and four seed-zero references. Development covers forty configurations, including sixteen multi-branch designs and independent-model, pretraining, and data-composition controls, using seeds 2027, 3407, and 7777 (Fig.~\ref{fig:corpus_coverage}).

\begin{table*}[t]
\centering
\caption{Evaluation roles and separation from training. Development and final test results are kept distinct from retrieval of training images. Prior use for model design is a separate limitation from image or identity overlap.}
\label{tab:experiment_design}
\footnotesize
\setlength{\tabcolsep}{4pt}
\renewcommand{\arraystretch}{1.12}
\begin{tabularx}{\textwidth}{p{3.9cm}p{4.4cm}X}
\toprule
Dataset and evaluation support & Relation to training & Interpretation in this study \\
\midrule
VeRi-776 and VeRi-Wild development & Identity-disjoint development partitions & Model development; not a fresh final test \\
VeRi-776 and VeRi-Wild official lists & Separate training and test partitions; prior experimental exposure & Retrospective test-list retrieval \\
CityFlow development & No shared identities or image paths in the checked manifest & Development retrieval \\
Vehicle Re-identification in Context development & No shared identities or image paths in the checked manifest & Development retrieval \\
CityFlow final-model source evaluation & All 66 query and 7,536 gallery paths occur in the training manifest & Training-image fit control; excluded from primary retrieval summaries \\
Vehicle Re-identification in Context final-model source evaluation & All 396 query and 7,913 gallery paths occur in the training manifest & Training-image fit control; excluded from primary retrieval summaries \\
VehicleX source evaluation & In-sample synthetic-domain retrieval & Source-fit analysis only \\
University at Albany Detection and Tracking test & Ground-truth trajectory crops; models inherit prior VeRi initialization & Crop retrieval; transfer back to VeRi is not an unseen-target test \\
Cross-dataset evaluations & Target sets have prior exposure; cross-database overlap unresolved & Retrospective transfer analysis \\
\bottomrule
\end{tabularx}
\end{table*}

Table~\ref{tab:experiment_design} distinguishes evaluation roles. Final-model CityFlow and Vehicle Re-identification in Context source evaluations reuse training images. Excluding these six fit controls from the 99 archived multi-branch runs leaves 93 primary retrieval comparisons; all records remain in the statistical companion.

VeRi-776 development uses 86 queries/5,476 gallery images for the original recipe and 85/5,428 for the loss-split recipe; official lists contain 1,678/11,579. VeRi-Wild Small contains 3,000/38,861, excluding twelve queries without valid cross-camera positives from metric means. CityFlow and Vehicle Re-identification in Context development are identity-disjoint; VehicleX source retrieval is in-sample. The University at Albany Detection and Tracking test uses trajectory-associated crops. Official-list and transfer evaluations are retrospective: targets have prior experimental exposure, and cross-database identity/image overlap is unresolved.

\subsection{Implementation Details}
\label{subsec:implementation}
DINOv3-pretrained ConvNeXt-Base~\cite{dinov3,convnext} uses one convolutional branch or two convolutional and two bottleneck-transformer branches, each returning 2,048 features. The first two backbone stages remain frozen. A 20-epoch branch warm-up precedes later-stage adaptation on seven graphics processors with 64 images per device and rank-local triplet mining. Each branch receives cross-entropy and triplet supervision. Coupled-decay Adam uses branch/backbone learning rates of $2.5\times10^{-4}$/$2.5\times10^{-5}$, resets optimizer state at the phase transition, and applies staged decay. The earlier study used shorter warm-up and full unfreezing~\cite{priorstudy}.

Strength in Diversity~\cite{mbr} combines ResNet-50, instance/batch normalization, and bottleneck-transformer branches with separate classification/metric objectives. Camera/view additive embeddings are evaluated on and off; its compact variant outputs four 512-dimensional descriptors. Inputs are $256\times256$; final VeRi-776 training uses 37,683 images versus 37,746 for the DINOv3 extension. The dual encoder pairs DINOv2 Vision Transformer Base ($14\times14$ patches) with DINOv3 ConvNeXt-Base at 224-pixel input~\cite{dinov2,dinov3,vit}. The Contrastive Language--Image Pretraining family~\cite{clip} uses Vision Transformer Base ($16\times16$ patches); its shared 512-dimensional output feeds one or four bias-free 2,048-dimensional projections. These are complete-system comparisons, not matched-capacity ablations.

Fixed-weight retrieval uses single-precision features, disabled reduced-precision tensor operations, and stable full-gallery ranking; mixed-precision training evaluations remain separate. Region tests replace each of four predetermined $1/4\times1/4$ regions with normalized zero, keeping gallery and metadata fixed. Initial gradient probes use sixteen identities with four images each on one rank; broader probes use twenty microbatches of four identities and four images each. Residual interventions reinitialize internal weights with a fixed seed and set gates to $10^{-6}$ or $10^{-3}$. Normalization state is restored after each intervention; probes use single precision and bfloat16. Optimizer controls distinguish explicit zero/absent gradients and fresh/saved moments.

Encoder timing removes unused private modules and training classifiers. Batch sizes one and 32 run on an otherwise idle NVIDIA GeForce RTX 3090 with 24 GiB memory, using single precision, disabled reduced-precision tensor operations, twenty warm-ups, and three blocks of sixty forwards. Each case repeats fixed inputs: the first training-probe image or first 32 images. Thus 180 timings measure execution repeatability, not distinct images. Preprocessing, input transfer, search, and sorting are excluded. Section~\ref{sec:deployment} specifies the complementary search workload; full configurations are supplied separately.

\subsection{Metrics and Comparison Rules}
Training contrasts use the named independent reference and the same branch in both terms of (\ref{eq:decomposition}); the dual-encoder recipe reference is DINOv3. Broader fixed-weight comparisons use the architectural first path (DINOv2 for the dual encoder) and strongest native branch. A sole-path concatenation alias remains a single-branch control.

Configuration summaries use one observation per seed and sample standard deviations. Fixed-weight effects use the latest evaluated epoch and median paired difference across saved versions, retaining version ranges. Epochs, versions, interfaces, and microbatches are repeated measurements, not seeds. Seed-zero references enter applicable functional probes but not three-seed estimates. Functional probes may include fit controls; each figure states its population. Sign counts are descriptive, and near-zero differences do not establish equivalence.

\section{Retrieval Quality and Computational Cost}
\label{sec:results}

\subsection{Useful Complementarity Depends on the Retained Features}
The final dual encoder improves mean average precision over its strongest component by $2.158\pm0.107$ percentage points on VeRi-776 and $1.793\pm0.026$ on VeRi-Wild. Its combination therefore contributes beyond choosing either encoder alone.

\begin{table*}[t]
\centering
\caption{Final-model aggregation and normalization effects. The upper panel contains 15 retrieval configurations; the lower panel contains two training-image fit controls. Values are three-seed means and sample standard deviations of mean-average-precision changes in percentage points, using the latest evaluable models and within-run medians. The fixed reference is the first architectural path (DINOv2 for the dual encoder); the strongest individual path is a retrospective reference. The alternative interface uses classification features after and metric-learning features before normalization for Strength in Diversity and compact grouped models, and all features before normalization otherwise. CityFlow and Vehicle Re-identification in Context reuse training images; the two principal benchmarks use previously exposed official lists.}
\label{tab:corpus_final_effects}
\footnotesize
\setlength{\tabcolsep}{3.5pt}
\renewcommand{\arraystretch}{1.10}
\begin{tabularx}{\textwidth}{>{\raggedright\arraybackslash}p{2.3cm}>{\raggedright\arraybackslash}Xrr>{\raggedright\arraybackslash}p{2.7cm}r}
\toprule
Evaluation setting & Model design & \shortstack{Native minus\\fixed path} & \shortstack{Native minus\\strongest path} & Alternative interface & \shortstack{Alternative minus\\all after} \\
\midrule
VeRi-776 & Additional final-only four-branch recipe & \meanstd{+0.222}{0.030} & \meanstd{+0.187}{0.016} & All before versus all after & \meanstd{+0.153}{0.098} \\
VeRi-776 & Compact grouped branches without camera/view embeddings & \meanstd{+3.346}{0.236} & \meanstd{+2.702}{0.011} & Mixed versus all after & \meanstd{-0.469}{0.088} \\
VeRi-776 & Dual DINOv2 and DINOv3 encoders & \meanstd{+4.371}{0.535} & \meanstd{+2.158}{0.107} & All before versus all after & \meanstd{-0.432}{0.094} \\
VeRi-776 & Four shared-input visual projections & \meanstd{-0.001}{0.005} & \meanstd{-0.008}{0.007} & All before versus all after & \meanstd{-0.234}{0.017} \\
VeRi-776 & Loss-split ConvNeXt branches & \meanstd{-0.149}{0.056} & \meanstd{-0.149}{0.056} & All before versus all after & \meanstd{+1.346}{0.084} \\
VeRi-776 & Original four-branch ConvNeXt & \meanstd{+0.191}{0.005} & \meanstd{+0.157}{0.027} & All before versus all after & \meanstd{+0.169}{0.052} \\
VeRi-776 & Strength in Diversity with camera/view embeddings & \meanstd{+2.834}{0.204} & \meanstd{+2.773}{0.163} & Mixed versus all after & \meanstd{-0.757}{0.156} \\
VeRi-776 & Strength in Diversity without camera/view embeddings & \meanstd{+2.717}{0.228} & \meanstd{+2.219}{0.048} & Mixed versus all after & \meanstd{-0.297}{0.044} \\
VeRi-Wild & Compact grouped branches without camera/view embeddings & \meanstd{+1.196}{0.031} & \meanstd{+1.126}{0.091} & Mixed versus all after & \meanstd{-0.408}{0.062} \\
VeRi-Wild & Dual DINOv2 and DINOv3 encoders & \meanstd{+2.122}{0.044} & \meanstd{+1.793}{0.026} & All before versus all after & \meanstd{-0.083}{0.013} \\
VeRi-Wild & Four shared-input visual projections & \meanstd{+0.002}{0.014} & \meanstd{-0.007}{0.009} & All before versus all after & \meanstd{+0.107}{0.019} \\
VeRi-Wild & Loss-split ConvNeXt branches & \meanstd{+0.273}{0.115} & \meanstd{+0.180}{0.190} & All before versus all after & \meanstd{-0.086}{0.044} \\
VeRi-Wild & Original four-branch ConvNeXt & \meanstd{+0.075}{0.028} & \meanstd{-0.155}{0.115} & All before versus all after & \meanstd{-0.206}{0.039} \\
VeRi-Wild & Strength in Diversity with camera/view embeddings & \meanstd{-1.451}{0.185} & \meanstd{-2.225}{0.272} & Mixed versus all after & \meanstd{+2.570}{0.122} \\
VeRi-Wild & Strength in Diversity without camera/view embeddings & \meanstd{+0.282}{0.154} & \meanstd{-0.561}{0.112} & Mixed versus all after & \meanstd{+0.970}{0.026} \\
\midrule
\multicolumn{6}{l}{\textit{Training-image fit controls (excluded from primary retrieval summaries)}} \\
CityFlow & Original four-branch ConvNeXt & \meanstd{+0.000}{0.000} & \meanstd{+0.000}{0.000} & All before versus all after & \meanstd{+0.000}{0.000} \\
Vehicle Re-identification in Context & Original four-branch ConvNeXt & \meanstd{+0.000}{0.000} & \meanstd{+0.000}{0.000} & All before versus all after & \meanstd{+0.000}{0.001} \\
\bottomrule
\end{tabularx}
\end{table*}

\begin{figure*}[!tp]
\centering
\includegraphics[width=\textwidth]{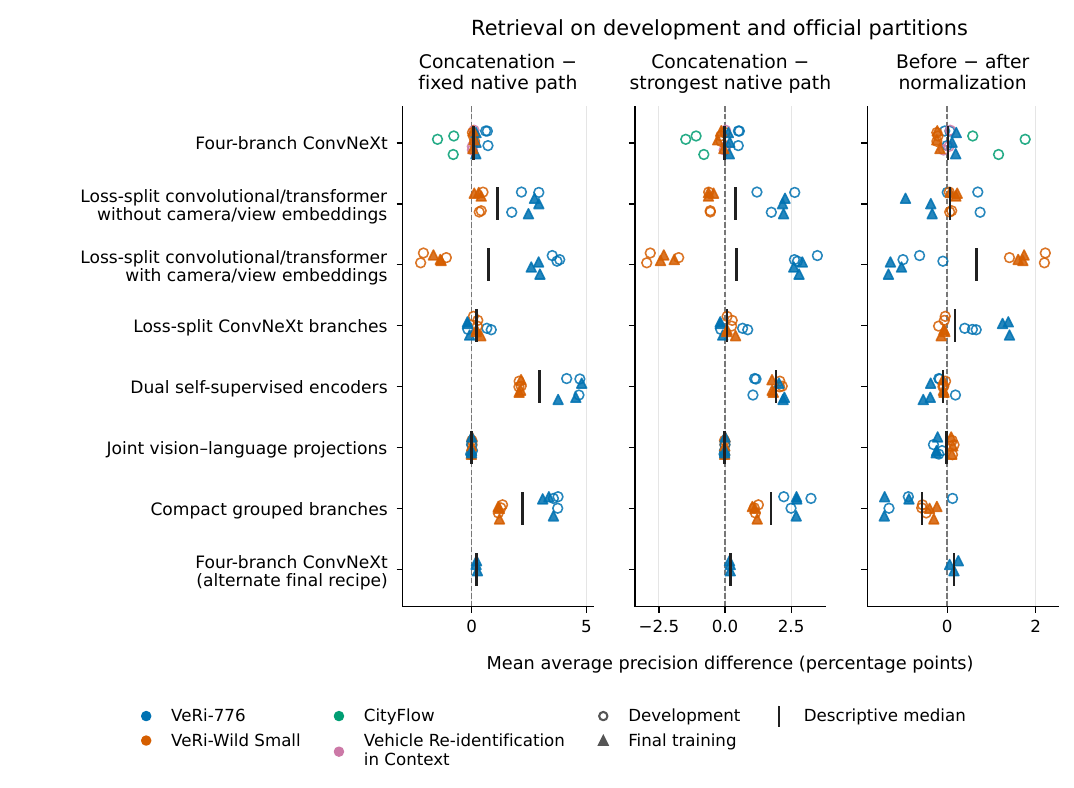}
\caption{Effects of aggregation and normalization on vehicle-image retrieval. Points represent 93 training runs evaluated on development or official retrieval partitions, summarized within each run at its latest evaluated epoch. The six final-model training-image controls are excluded. Left: concatenation minus the fixed first path. Middle: concatenation minus the retrospectively strongest native path. Right: all-before minus all-after normalization. Colors identify datasets, marker shapes distinguish training phases, and bars show medians.}
\label{fig:corpus_readout_effects}
\end{figure*}

Other architectures behave differently. Compact grouped features gain $2.702\pm0.011$ points over their strongest output on VeRi-776, whereas camera/view-conditioned Strength in Diversity loses $2.225\pm0.272$ points on VeRi-Wild. Shared visual projections change little. The narrower distribution against the strongest path in Fig.~\ref{fig:corpus_readout_effects} also shows that some gains against a fixed path can be obtained by selecting a better individual output. Training-image controls remain separate in Table~\ref{tab:corpus_final_effects} and do not enter these summaries.

\subsection{Learning Gains Do Not Necessarily Require Aggregated Inference}
\begin{figure*}[!tp]
\centering
\includegraphics[width=\textwidth]{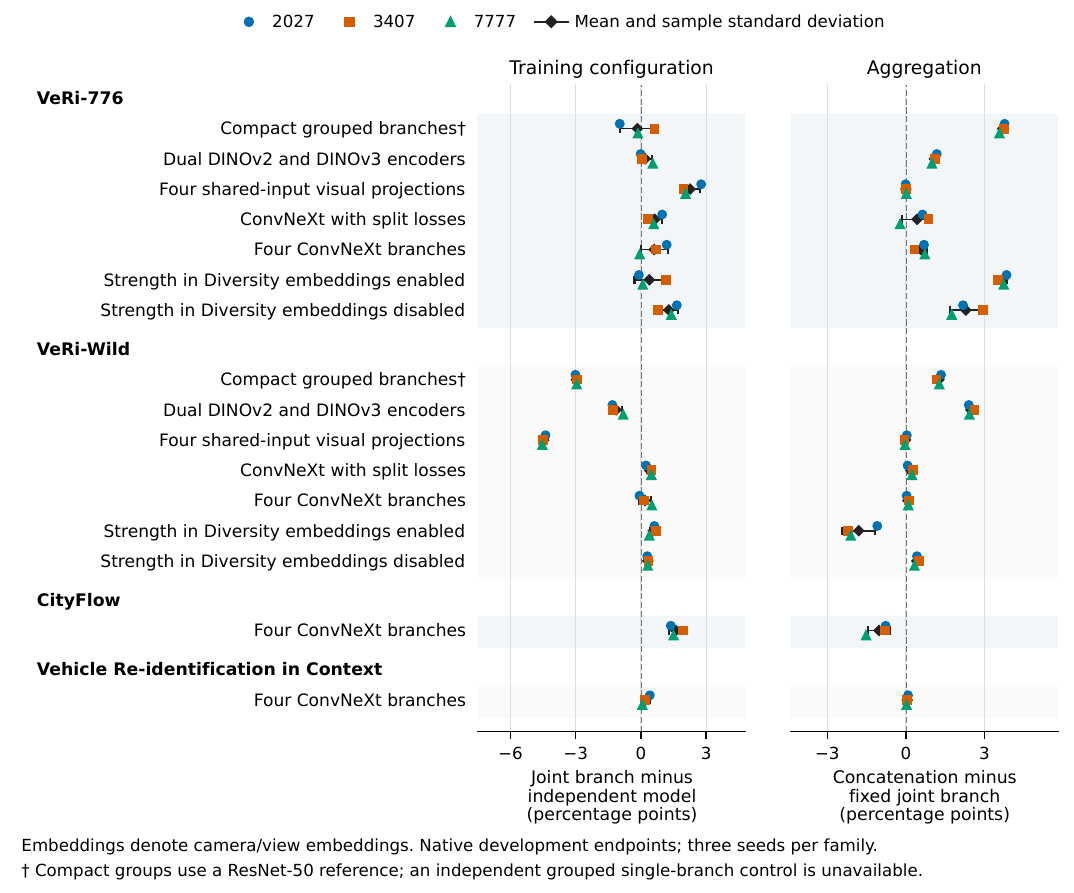}
\caption{Separating training-configuration effects from aggregation gains in sixteen development configurations (48 jointly trained runs). Left: a specified jointly trained branch minus its named independent reference. Right: concatenation minus that same joint branch. Points show three training seeds; black symbols and bars show means and sample standard deviations. The 36 independent reference runs are reused in some comparisons. Dagger-marked compact-group comparisons use an independent residual-network reference because a grouped single-branch control is unavailable. The dual-encoder training comparison uses DINOv3; subsequent fixed-first-path comparisons use DINOv2. The contrasts measure complete training recipes, including their capacity and optimization differences.}
\label{fig:corpus_training_effects}
\end{figure*}

In CityFlow development, joint training improves the specified branch by 1.605 percentage points over the independent reference, but concatenation loses 1.026 points. The benefit is already present before aggregation. In the VeRi-Wild dual encoder, the joint DINOv3 branch instead loses 1.139 points while aggregation adds 2.481 points, offsetting weaker individual retrieval (Fig.~\ref{fig:corpus_training_effects}).

These complete-configuration comparisons have matched development epoch lengths and query/gallery counts, but differ in capacity, supervision, and some implementation details. They do not isolate branch count under a matched optimization budget. Synthetic-data mixing, initialization, and camera/view embeddings likewise affect the reference and must be distinguished from aggregation.

\subsection{The Encoder Cost of Retaining Additional Paths}
\label{sec:deployment}
Table~\ref{tab:corpus_cost_summary} summarizes single-path savings across the replicated multi-branch models; the statistical companion gives run-level distributions.

\begin{table*}[t]
\centering
\caption{Resources saved by retaining a single path across eight architectural groups (99 replicated multi-branch runs). Entries are medians of run-level saving percentages; positive latency savings indicate faster extraction. Parameter storage and encoder latency at batch sizes one and 32 use the same single-precision protocol. The table summarizes resource savings across training and evaluation settings; their retrieval accuracies are compared within the corresponding settings.}
\label{tab:corpus_cost_summary}
\footnotesize
\setlength{\tabcolsep}{3.5pt}
\renewcommand{\arraystretch}{1.10}
\begin{tabularx}{\textwidth}{>{\raggedright\arraybackslash}Xrrrr}
\toprule
Architectural group & Runs & \shortstack{Parameter storage\\saving (\%)} & \shortstack{Batch-one latency\\saving (\%)} & \shortstack{Batch-32 latency\\saving (\%)} \\
\midrule
Additional final-only four-branch recipe & 3 & 39.5 & 32.8 & 20.5 \\
Compact grouped branches & 12 & 0.0 & 5.9 & 0.5 \\
DINOv2 and DINOv3 dual encoders & 12 & 68.5 & 55.2 & 51.5 \\
DINOv3 loss-split branches & 12 & 39.5 & 31.2 & 20.6 \\
Loss-split branches (with camera/view embeddings) & 12 & 58.8 & 39.7 & 49.5 \\
Loss-split branches (without camera/view embeddings) & 12 & 60.2 & 41.6 & 49.6 \\
Original four-branch shared backbone & 24 & 39.5 & 32.7 & 20.6 \\
Shared visual projections (four) & 12 & 3.5 & 3.4 & 0.9 \\
\bottomrule
\end{tabularx}
\end{table*}

Removing private modules saves encoder work, whereas selecting a compact group or shared projection retains most of the backbone. Single-path export saves median parameter storage of 68.5\% and batch-one latency of 55.2\% for dual encoders, compared with 0.0\% and 5.9\% for compact grouped models. These savings must be paired with the selected output's retrieval quality.

Quality and cost use the same weights and interface. Shared visual projections' timed interface differs from the native aggregation interface, so those contrasts remain separate. Batch-one latency is also variable: single-path export occasionally measures slower. Repeated blocks characterize this variation under the fixed-input workload in Section~\ref{subsec:implementation}.

\subsection{Gallery Cost and the Quality of Returned Candidates}
Source-fitted compression changes gallery costs while retaining the encoder. The 81 development cases combine three representations, nine index settings, and three seeds, using epoch-76 VeRi-776 models, 86 queries, 5,476 gallery images, and 32,184 source-training samples for fitting. Timing covers predecoded-input encoding, projection, host transfer, and Faiss search~\cite{faiss}, excluding disk decoding and request queueing.

\begin{table*}[t]
\centering
\caption{Quality--cost tradeoffs for three representations and nine gallery-index settings on VeRi-776, each evaluated with three seeds. Cells give mean truncated average precision at 100 candidates (percent) / maximum block 95th-percentile latency across seeds (milliseconds) / mean index storage (MiB). Projection uses source-fitted principal components. Quantized indices use optimized product quantization, 256 inverted lists, and 64 eight-bit subquantizers; row labels specify projection dimension and probed lists. Timing includes the predecoded-input pipeline, and quality measures the returned candidate ranking.}
\label{tab:corpus_search_all}
\footnotesize
\setlength{\tabcolsep}{3.5pt}
\renewcommand{\arraystretch}{1.10}
\begin{tabularx}{\textwidth}{>{\raggedright\arraybackslash}p{4.0cm}XXX}
\toprule
Descriptor and index & Independent branch & Joint fixed branch & Concatenation \\
\midrule
Original descriptors; exact index & 81.00 / 17.09 / 42.78 & 81.82 / 16.33 / 42.78 & 82.44 / 26.43 / 171.12 \\
512 principal components; exact index & 80.98 / 12.69 / 10.70 & 81.50 / 13.51 / 10.70 & 82.08 / 11.73 / 10.70 \\
1,024 principal components; exact index & 80.97 / 8.16 / 21.39 & 81.70 / 8.78 / 21.39 & 82.11 / 16.35 / 21.39 \\
512 components; 4 probed lists & 73.82 / 9.85 / 2.38 & 72.09 / 16.73 / 2.38 & 73.77 / 10.98 / 2.38 \\
512 components; 16 probed lists & 77.91 / 7.46 / 2.38 & 76.42 / 13.33 / 2.38 & 78.63 / 13.89 / 2.38 \\
512 components; 64 probed lists & 78.19 / 7.64 / 2.38 & 77.11 / 13.23 / 2.38 & 79.06 / 11.07 / 2.38 \\
1,024 components; 4 probed lists & 72.06 / 12.95 / 6.38 & 70.24 / 15.67 / 6.38 & 72.54 / 20.24 / 6.38 \\
1,024 components; 16 probed lists & 75.35 / 9.92 / 6.38 & 74.00 / 16.73 / 6.38 & 76.39 / 11.23 / 6.38 \\
1,024 components; 64 probed lists & 75.57 / 15.17 / 6.38 & 74.48 / 14.48 / 6.38 & 76.69 / 11.56 / 6.38 \\
\bottomrule
\end{tabularx}
\end{table*}

\begin{figure*}[!tp]
\centering
\includegraphics[width=\textwidth]{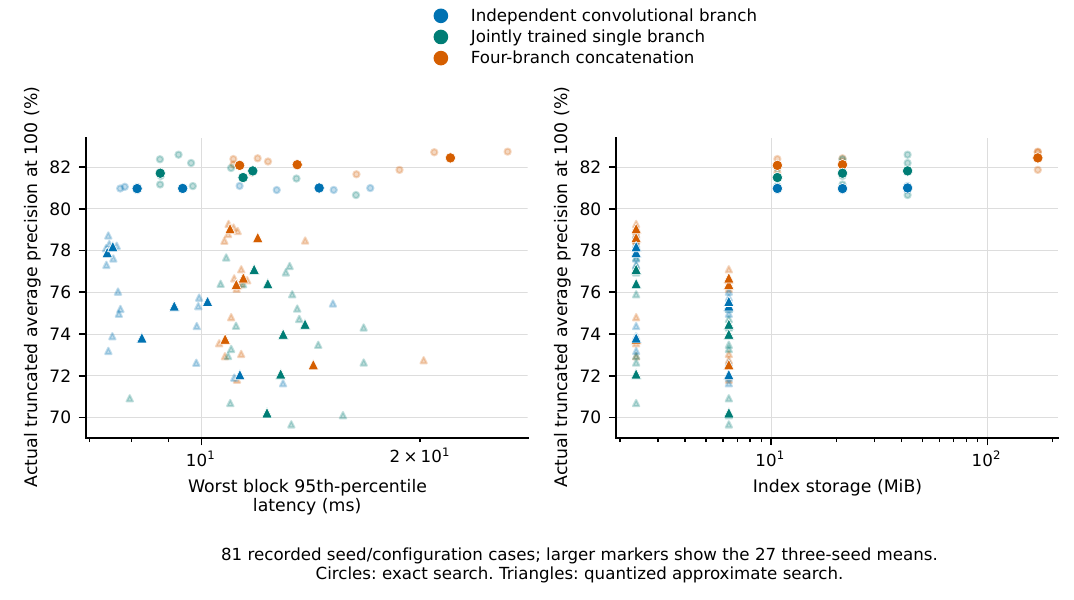}
\caption{Quality and resource requirements of the returned vehicle-candidate list. Small markers denote 81 development cases and larger markers their 27 three-seed configuration means. Colors distinguish the independent branch, a joint-model branch, and concatenation; circles and triangles denote exact and quantized approximate search. Quality is actual truncated average precision at 100 candidates. Cost is the worst measured block 95th-percentile latency (left) or index storage (right). Table~\ref{tab:corpus_search_all} lists all nine index settings.}
\label{fig:corpus_search}
\end{figure*}

Principal-component projection reduces descriptor storage and search latency while preserving much of the exact-ranking quality; the complete model artifact can nevertheless grow through added projection parameters. Quantized search~\cite{opq} imposes a further tradeoff: projected exact concatenation achieves 82.081\% truncated average precision at 100 candidates, versus 73.769\% for the four-list approximate index despite similar Rank-10 accuracy. The actual returned list, rather than an early-rank statistic alone, must therefore be assessed alongside cost.

\subsection{The Export Interface Can Change the Preferred Representation}
For loss-split ConvNeXt, exporting before rather than after batch normalization changes mean average precision by $+1.346\pm0.084$ points on VeRi-776 and $-0.086\pm0.044$ on VeRi-Wild. Camera/view-conditioned Strength in Diversity's mixed interface changes it by $-0.757\pm0.156$ and $+2.570\pm0.122$ points, respectively. The mixed interface retains classification features after normalization and metric-learning features before it; it differs from exporting every feature before normalization.

These opposite effects require choosing the interface on identity-disjoint development data, with weights, filtering, and returned-list length fixed. Figure~\ref{fig:corpus_readout_effects} summarizes the variation, and Section~\ref{sec:diagnostic_design} explains the geometry. The selected interface must remain fixed for final evaluation.

\subsection{Dependence on Available Visual Evidence and Evaluation Domain}
With the gallery unchanged, prescribed query-region masks preserve the aggregation benefit for many models, but not all (Fig.~\ref{fig:corpus_mechanisms}(c)). They test missing regions rather than natural occlusion. Query-level results likewise contain both corrected and damaged orderings; the statistical companion reports these patterns, which aggregate accuracy can conceal.

\begin{figure*}[!tp]
\centering
\includegraphics[width=\textwidth]{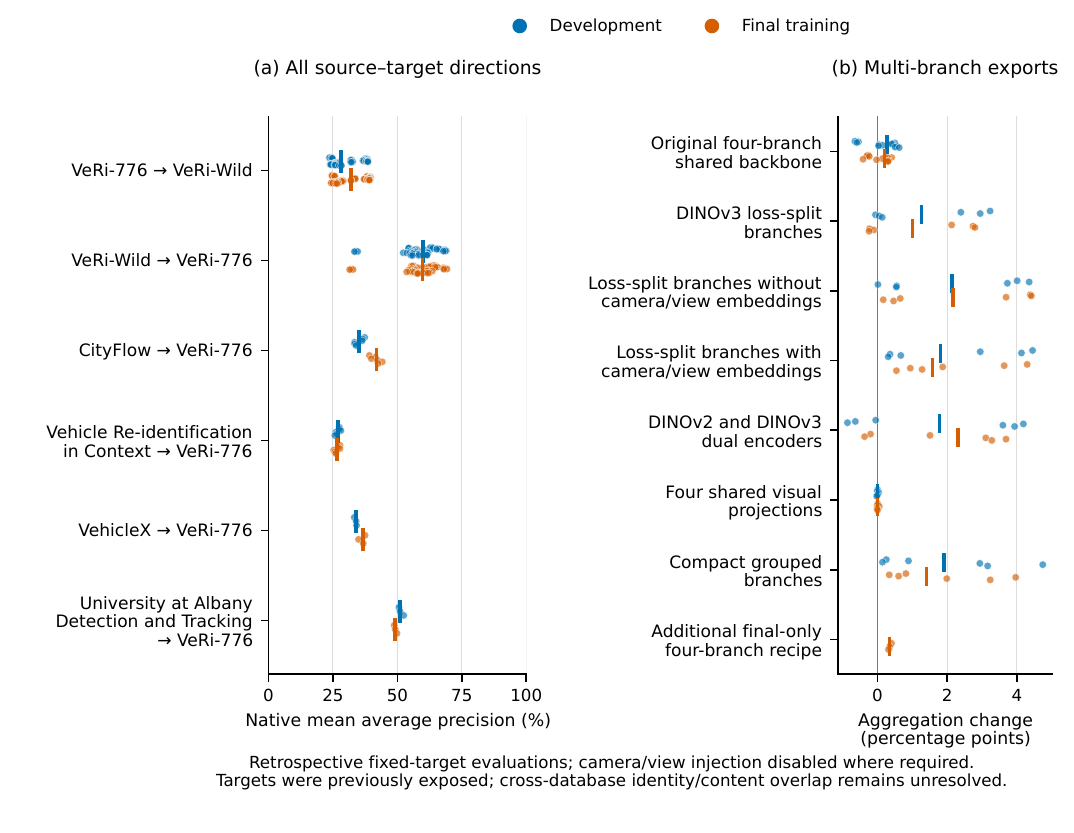}
\caption{Variation in cross-dataset retrieval and aggregation gains. Left: target mean average precision for 246 training runs across the six source datasets, with four seed-zero controls analyzed separately. Right: concatenation minus the architectural first path for all 99 replicated multi-branch runs. Each point summarizes the latest evaluated epoch using within-run medians across weight versions. Visual-only exports bypass target camera/view information. The target evaluations are retrospective, cross-database identity/content overlap is unresolved, and trajectory-trained models retain prior VeRi initialization.}
\label{fig:corpus_transfer}
\end{figure*}

VehicleX illustrates why source fit alone is insufficient: models retrieve their synthetic training images almost perfectly but perform much worse on real vehicles. Target accuracy and aggregation gains vary with the recipe and transfer direction. These comparisons are retrospective: targets have prior exposure, cross-database overlap is unresolved, and trajectory-trained models inherit VeRi initialization. They establish sensitivity to evaluation conditions, not unseen-city performance.

\section{Explaining Representation Tradeoffs}
\label{sec:diagnostic_design}

\subsection{Useful Complementarity Changes Vehicle Orderings}
For a query $q$, relevant image $g^+$, and irrelevant image $g^-$, let $u_h$ be a unit-normalized branch descriptor and $s_h(q,g)=u_h(q)^\top u_h(g)$. Its ranking margin is
\begin{equation}
m_h(q,g^+,g^-)=s_h(q,g^+)-s_h(q,g^-).
\label{eq:ranking_margin}
\end{equation}
A positive margin ranks the relevant image ahead of the specified irrelevant image. For separately normalized branches with nonnegative weights summing to one,
\begin{equation}
\begin{aligned}
u_C(x)&=[\sqrt{w_1}u_1(x);\ldots;\sqrt{w_H}u_H(x)],\\
s_C(q,g)&=\sum_{h=1}^{H}w_h s_h(q,g),\qquad
m_C=\sum_{h=1}^{H}w_h m_h.
\end{aligned}
\label{eq:concat_kernel}
\end{equation}
Equal weights give $w_h=1/H$; normalizing only after raw concatenation instead induces sample-dependent weights through branch norms.

With two branches weighted by $\alpha$ and $1-\alpha$, $0<\alpha<1$, a correct first-branch ordering becomes a failure precisely when
\begin{equation}
m_1>0,\qquad m_2\leq-\frac{\alpha}{1-\alpha}m_1,
\label{eq:margin_reversal}
\end{equation}
with ties counted as failures. For $R_h=\Pr(m_h\leq0)$ over specified query--positive--negative triples,
\begin{equation}
\begin{aligned}
R_C-R_1={}&\Pr(m_1>0,m_C\leq0)\\
 &-\Pr(m_1\leq0,m_C>0).
\end{aligned}
\label{eq:rescue_damage}
\end{equation}
This identity concerns pairwise errors, not mean average precision. Geometric diversity, including centered kernel alignment~\cite{cka} and feature spectra, does not determine whether disagreements correct vehicle orderings.

The DINOv2/DINOv3 gain belongs to the evaluated Vision Transformer--ConvNeXt combination, which changes both pretraining and architecture. Their individual contributions require matched contrasts.

\subsection{The Export Interface Reweights Matching Evidence}
At evaluation, batch normalization applies an affine transformation $\tilde z=Az+b$, where $A$ is diagonal. Subsequent cosine matching becomes
\begin{equation}
\begin{aligned}
\tilde s(q,g)&=\frac{N(q,g)}{\|Az_q+b\|_2\|Az_g+b\|_2},\\
N(q,g)&=z_q^\top A^\top A z_g
+b^\top A(z_q+z_g)+b^\top b.
\end{aligned}
\label{eq:bn_geometry}
\end{equation}
The matrix $A^\top A$ reweights directions, while $b$ changes the origin and denominators. Unit normalization does not undo these effects. Identity and nuisance directions may consequently receive different weights, explaining why the export interface~\cite{bnneck} matters. Assigning a measured score change to particular directions requires additional measurements.

\subsection{Functional Capacity and Unused Computation}
A private residual path has the form
\begin{equation}
y=x+\gamma\odot F_\theta(x),\qquad
\nabla_\theta\mathcal{L}=J_\theta F_\theta(x)^\top
\operatorname{diag}(\gamma)\nabla_y\mathcal{L}.
\label{eq:gated_path}
\end{equation}
The gate scales both the output and internal gradient~\cite{layerscale}, allowing functional contribution to be much smaller than nominal capacity.

\begin{figure*}[!tp]
\centering
\includegraphics[width=\textwidth]{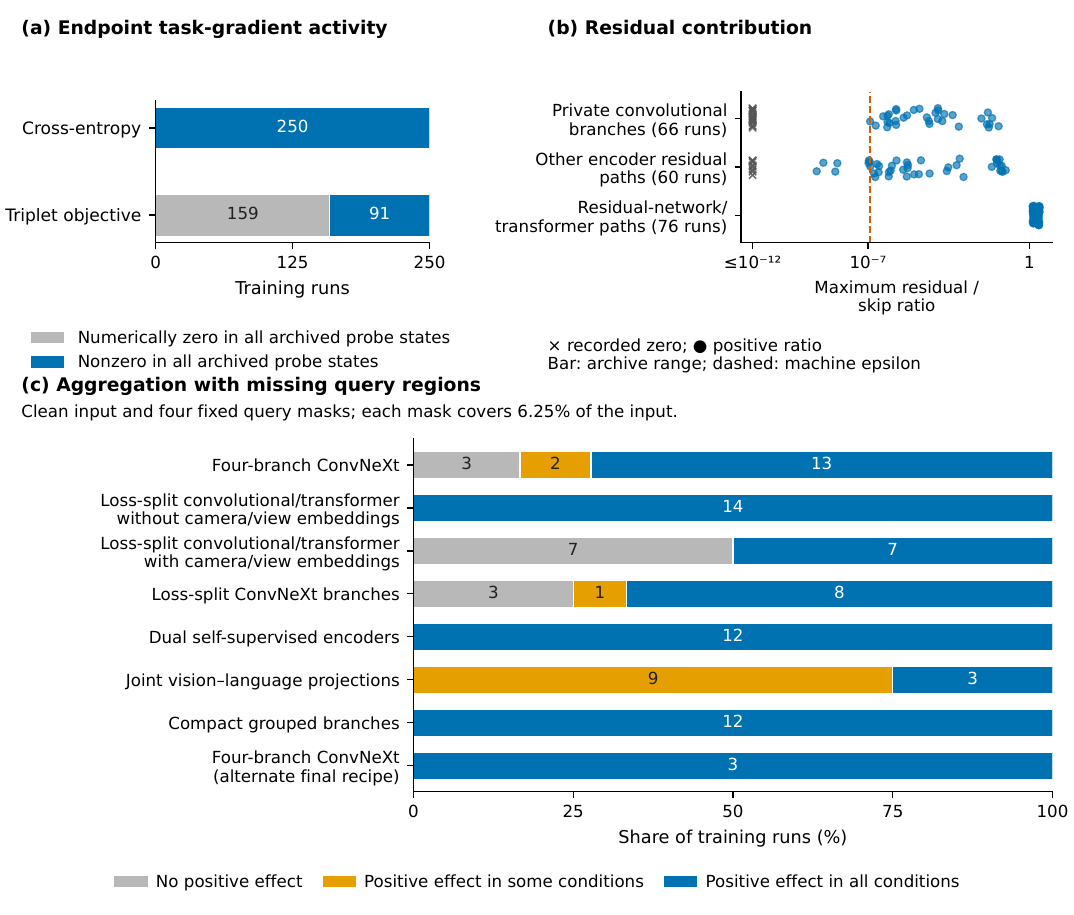}
\caption{Functional contributions of learned paths and their response to missing query regions. (a) Objective-gradient measurements for 250 trained models over twenty fixed training microbatches; zero denotes numerical zero across the tested paths and weight versions. (b) Residual-to-skip measurements for 202 models with applicable modules, with points and ranges summarizing weight versions at the latest measured epoch. Crosses denote reported zeros; positive values below the display floor remain distinct. The dashed line marks single-precision machine epsilon, not a retrieval-importance threshold. (c) Ranking gains for 97 multi-branch runs, including four seed-zero controls but excluding six training-image fit controls, under clean inputs and four predetermined query-region masks. Sample sizes refer to training runs and differ with the applicable experiment.}
\label{fig:corpus_mechanisms}
\end{figure*}

Some private ConvNeXt residuals fall below single-precision epsilon, while other paths retain measurable activity (Fig.~\ref{fig:corpus_mechanisms}(b)). Epsilon is a numerical reference, not a retrieval-importance threshold. Subsequent projection and normalization can still change similarities; identical similarities instead preserve the ranking in (\ref{eq:concat_kernel}).

The restoration experiment locates contraction in both gates and internal weights. Resetting the gate alone is insufficient; resetting both restores local outputs and task gradients. Bypassing contracted residuals usually leaves retrieval unchanged on the tested images, identifying unused computation without establishing inactivity as the cause of aggregation loss.

Endpoint probes show persistent cross-entropy signals and sometimes numerically inactive triplet signals (Fig.~\ref{fig:corpus_mechanisms}(a)). Coupled-decay Adam also contracts parameters under zero task gradients, with different trajectories without decay or with decoupled decay~\cite{adam,adamw}. These controls explain local contraction; improved retrieval after an optimizer change still requires matched training.

\section{Discussion}
\label{sec:discussion}

\subsection{What Makes an Additional Representation Worth Retaining?}
The dual encoder demonstrates useful evidence beyond either component, whereas other combinations repeat information or disturb the ranking. Extra paths can also improve learning without all being needed at inference. Representation selection should therefore assess the executable encoder, exported features, and search rule together. Neither low residual magnitude nor high geometric diversity is sufficient to choose a model: the decision concerns the returned vehicle ranking at a measured cost.

Section~\ref{subsec:acceptance_protocol} makes this comparison explicit. A tight latency budget may favor a compact export within an accepted quality tolerance; a larger budget may justify the dual encoder's gain. The application defines these limits, and data reserved from selection must test the resulting configuration. The protocol provides recommendations and retrospective evidence, rather than a prospectively validated selection algorithm.

\subsection{Relation to the Earlier Preprint}
\label{subsec:prior_relation}
The earlier study~\cite{priorstudy} reported limited gains in its tested configurations. The expanded evidence supports conditional complementarity rather than a general redundancy rule (Table~\ref{tab:prior_relation}). A single backbone can contain several branches, and asymmetric frozen-anchor fusion differs from joint dual-encoder training. These changes in references and recipes explain why the findings need not coincide.

\begin{table*}[t]
\centering
\caption{Relationship between the earlier preprint and the present study. Differences in experimental conditions are separated from the revised interpretation of branch value.}
\label{tab:prior_relation}
\footnotesize
\setlength{\tabcolsep}{4pt}
\renewcommand{\arraystretch}{1.12}
\begin{tabularx}{\textwidth}{p{2.5cm}XX}
\toprule
Comparison & Earlier preprint~\cite{priorstudy} & Present evidence and interpretation \\
\midrule
Reference system & A strong single backbone, which could contain jointly trained branches & Separately trained single-branch controls distinguish a backbone count from a branch count \\
Training and coverage & Single-seed results within one foundation-model family; a shorter warm-up and full unfreezing in the earlier recipe & Replicated configurations with additional architectures and training recipes; configuration effects retain those differences \\
Cross-backbone fusion & Asymmetric frozen-anchor training showed limited net gains under the tested recipes & Joint dual encoders show positive gains in several settings; a different training design can yield a different outcome \\
Shared-backbone aggregation & Limited gains in the tested converged configurations motivated a broad redundancy interpretation & Positive and negative gains across the expanded population favor conditional, measured complementarity \\
Efficiency & An efficient strong-backbone solution under the earlier retrieval and re-ranking workload & Retained-path encoding and descriptor search expose distinct quality--cost choices; no single frontier is asserted across workloads \\
\bottomrule
\end{tabularx}
\end{table*}

\subsection{Evidence Boundaries and Further Tests}
Primary retrieval summaries exclude training-image controls. Development results and previously examined official lists remain distinct; repeated test exposure and unresolved cross-database overlap limit untouched-domain claims. Fixed-weight comparisons isolate aggregation or export changes more closely than independent-versus-joint training. Although development epochs and evaluation counts match, optimization steps, capacity, and all training settings are not verified identical. Claims about branch count itself require matched training.

Fixed-input encoder timings and development-gallery search characterize their stated workloads. Multi-camera service throughput, trajectory accuracy, and travel-time estimation require separate application tests. The present results establish retrieval--resource tradeoffs for those later comparisons.

\section{Conclusion}
Useful complementarity depends on the learned features, export interface, and retrieval workload. The dual encoder improves both principal benchmarks, whereas shared-backbone combinations vary by configuration and dataset. Separating training from aggregation identifies when better learning requires retaining extra outputs.

The proposed evaluation protocol pairs a fixed reference and reserved evaluation data with application-defined quality and resource limits. It supports retaining larger representations when their gains justify the cost and compact ones when extra features add little. The evidence concerns image retrieval and the measured encoder/search workloads; downstream tracking and traffic measurements require separate tests.

\section*{Acknowledgment}
OpenAI Codex assisted with drafting and revising the Abstract and Sections I--VIII, LaTeX preparation, and code for statistical aggregation, checking, and figure rendering. Plots derive from recorded data and the model diagram uses original vector schematics; no experimental observations or vehicle images were synthesized. Scientific interpretation, verification, and final approval remain the authors' responsibility.

\bibliographystyle{IEEEtran}
\bibliography{references}
\end{document}